\documentclass{article}

\usepackage{microtype}
\usepackage{graphicx}
\usepackage{booktabs}
\usepackage{amsmath,amssymb}
\usepackage{xcolor}
\usepackage{multirow}
\usepackage{algorithm}
\usepackage{algorithmic}
\usepackage{hyperref}

\usepackage[preprint]{icml2027}
\hypersetup{pdfsubject={Preprint}, pdfauthor={Yingming Mao, Siyuan Feng}}

\icmltitlerunning{SpillKV: Zero-Training Read-Time Recoverable Forgetting}

\begin{document}

\twocolumn[
\icmltitle{SpillKV: Zero-Training Read-Time Recoverable Forgetting\texorpdfstring{\\}{ }with Bounded Working Memory}

\icmlsetsymbol{equal}{*}

\begin{icmlauthorlist}
\icmlauthor{Yingming Mao}{xjtu,sii}
\icmlauthor{Siyuan Feng}{sii}
\end{icmlauthorlist}

\icmlaffiliation{xjtu}{Xi'an Jiaotong University}
\icmlaffiliation{sii}{Shanghai Innovation Institute}

\icmlkeywords{Long-Context Language Models, Bounded Working Memory, KV Cache Eviction, Hybrid Attention-Recurrent Architectures, Context Extrapolation}

\vskip 0.3in
]

\printAffiliationsAndNotice{Code: \url{https://github.com/Yingming-Mao/SpillKV}. }

\begin{abstract}
Scaling language models to long contexts typically couples GPU KV-cache memory linearly to sequence length, treating KV eviction as irreversible loss.
We present \textbf{SpillKV}, a \textbf{zero-training, read-time} bounded working-memory engine backed by a lossless plain-text host archive ($L_3$), turning GPU eviction into \emph{recoverable forgetting}.
Over frozen pure Transformers and hybrid GDN--GQA models, SpillKV streams chunks through a fixed 16K paged KV pool using chunk-end shadow probing, sink-masked online rescoring, compact RoPE over unrotated keys, and architecture-dependent query pinning.
On LongBench~v2 and AA-LCR-100 across 32B pure-Transformer and 35B hybrid backbones, SpillKV matches Full~KV (50.0\% vs.\ 47.5\% and 50.0\% vs.\ 52.0\%) while cutting peak memory and latency and beating equal-budget sliding windows by up to $+42.0$\,pp.
Without YaRN, compact RoPE extrapolates a 256K-native 32B model to 512K (100\%) and 1M tokens (70\%) at constant GPU memory, and state-carrying Pass-2 rereading recovers 19/20 reverse-order 512K clues after deleting the linking hint.
\end{abstract}

\section{Introduction}
\label{sec:intro}

Scaling language models to long documents and multi-file dossiers has largely meant scaling GPU KV-cache memory linearly with context length $T$, driving quadratic attention cost and memory pressure at 128K--1M tokens.
Yet human readers routinely process books far larger than working memory: we hold a compact active state, discard verbatim details that remain on the page, and reread earlier chapters once a later clue clarifies what matters.
This observation raises a focused architectural question: \emph{when the complete plain-text history remains lossless on host memory or disk, can a strictly frozen language model decouple archive length $T$ from GPU working memory purely at read time, with zero training?}

\begin{figure*}[t]
  \centering
  \includegraphics[width=\textwidth]{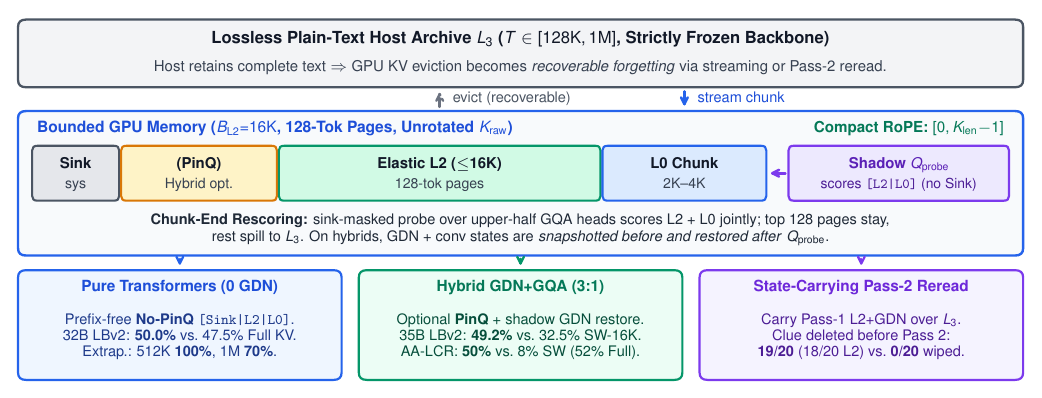}
  \caption{\textbf{Zero-training read-time SpillKV architecture.} The complete plain-text archive remains lossless on the host ($L_3$), making GPU KV eviction recoverable. SpillKV streams chunks through a frozen backbone with a fixed 16K L2 pool \texttt{[Sink | (PinQ) | L2 | L0]}, unrotated $K_{\mathrm{raw}}$ pages, compact RoPE over $[0, K_{\mathrm{len}}{-}1]$, and chunk-end shadow probing with same-pass online rescoring (snapshotting/restoring GDN states on hybrids). Pure Transformers use prefix-free \texttt{No-PinQ}, hybrids optionally enable copy-head-masked \texttt{PinQ}, and optional Pass-2 rereading carries Pass-1 working state back over $L_3$.}
  \label{fig:overview}
\end{figure*}

Prior KV-eviction methods~\citep{zhang2023h2o,xiao2024streamingllm,li2024snapkv,cai2024pyramidkv,liu2025chunkkv} generally treat GPU eviction as permanent loss of the evicted text.
Closest to our streaming design, \textbf{FINCH}~\citep{corallo2024finch} introduced prompt-guided chunked KV compression on pure Transformers, already incorporating rotary position adjustment for retained keys and joint scoring of retained and incoming tokens (\S5.1).
SpillKV builds on prompt-guided chunked compression with four specific distinctions: (i)~preserving a lossless plain-text host archive $L_3$ so evicted passages can be revisited via state-carrying Pass-2 rereading when clues arrive late; (ii)~managing a single shared 128-token paged L2 pool scored across upper-half GQA layers rather than layer-specific token eviction schedules; (iii)~explicitly snapshotting and restoring recurrent Gated DeltaNet (GDN) and short convolution states during chunk-end probing on hybrid architectures; and (iv)~identifying architecture-dependent behavior of query prefix pinning (\texttt{PinQ} vs.\ \texttt{No-PinQ}) across pure Transformers and hybrids.

Conceptually, when an unbounded plain-text archive $L_3$ stays intact on the host, the ideal retention value of passage $p$ for query $q$ is not its standalone salience, but its counterfactual recovery loss:
\begin{equation}
  U_{\mathrm{keep}}(p \mid q) \;=\; \mathcal{L}_{\mathrm{evict+recover}}(p, q) \;-\; \mathcal{L}_{\mathrm{keep}}(p, q).
  \label{eq:ukeep}
\end{equation}
Equation~\eqref{eq:ukeep} serves as conceptual motivation rather than an analytically bounded objective: our read-time engine does not estimate $\mathcal{L}_{\mathrm{evict+recover}}$ directly, and instead uses a fast attention-concentration heuristic (Eq.~\ref{eq:page_score}) to prioritize passages during single-pass scanning while relying on lossless $L_3$ to support state-carrying Pass-2 rereading when linking evidence appears after relevant candidates were already evicted.

We instantiate this design in \textbf{SpillKV} (Figure~\ref{fig:overview}), a \textbf{zero-training} read-time engine over strictly frozen backbones (zero weight updates or adapters) spanning two 3:1 GDN+GQA hybrids (Qwen3.5-9B~\citep{qwen2026qwen35_9b}, Qwen3.6-35B-A3B~\citep{qwen2026qwen36_35b}) and two pure Transformers (Qwen2.5-VL-7B~\citep{bai2025qwen25vl}, Qwen3-VL-32B-Instruct~\citep{bai2025qwen3vl}).
Our main empirical contributions are:
\begin{itemize}
  \item \textbf{Public benchmarks:} On 120-item Short/Medium \textbf{LongBench~v2} (16K L2), header-matched Qwen3-VL-32B (\texttt{No-PinQ}) scores \textbf{50.0\%} vs.\ \textbf{47.5\%} Full~KV ($+5/-2$, $p{=}0.453$) and \textbf{45.8\%} SW-16K ($+14/-9$, $p{=}0.405$) with 16.5\,GiB lower peak memory (80.1 vs.\ 96.6\,GiB) and 28.6\% lower latency (20.1 vs.\ 28.1\,s). On hybrid 35B-A3B, \texttt{No-PinQ} reaches \textbf{43.3\%} (+10.8\,pp vs.\ SW-16K, $p{=}0.0192$) and \texttt{PinQ} reaches \textbf{49.2\%} (+16.7\,pp vs.\ SW-16K, $p{=}0.00032$; $p{=}0.8318$ vs.\ Full~KV; $p{=}0.2295$ vs.\ \texttt{No-PinQ}). On matched, no-tool, zero-truncation \textbf{AA-LCR-100} ($n{=}100$, cross-family 32B judge), 35B SpillKV scores \textbf{50.0\%} vs.\ \textbf{52.0\%} Full~KV ($p{=}0.860$; \textbf{96.2\%} of Full~KV) and \textbf{8.0\%} SW-16K (\textbf{+42.0\,pp}, $p{=}4.46{\times}10^{-10}$).
  \item \textbf{Design ablations \& zero-YaRN extrapolation:} Internal ablations isolate compact RoPE, 128-token paging, shadow GDN restoration, and prefix pinning. Without YaRN, compact RoPE extrapolates 256K-native 32B on $M{=}256$ 2-hop streams to \textbf{512K (100\%, $n{=}15$)} and \textbf{1M (70\%, $n{=}10$)} at \textbf{68.33\,GiB peak} (vs.\ \textbf{0\%} with sparse position IDs at 512K), while \texttt{PinQ} collapses 7B 64K 2-hop from \textbf{100.0\%} to \textbf{6.7\%}.
  \item \textbf{Matched 512K causal rereading \& verified scaling:} Deleting the late clue before Pass~2 ($M{=}256$, $n{=}20$, 9B) recovers \textbf{19/20} (\textbf{18/20} L2-only vs.\ \textbf{0/20} GDN-only, $p{=}7.63{\times}10^{-6}$) vs.\ \textbf{0/20} wiped ($p{=}3.81{\times}10^{-6}$). On 1$\times$H200 (141\,GB nominal), 9B \texttt{dual\_rescore} scans 128K--1M synthetic tokens in \textbf{9.11--67.86\,s} (approx.\ linear post-warmup) at flat \textbf{18.54\,GiB}, alongside end-to-end LongBench~v2 savings.
\end{itemize}

\section{Background and Architectural Motivation}
\label{sec:background}

\paragraph{Pure Transformers vs.\ Hybrid GDN+GQA Models.}
Pure Transformers (Qwen3-VL-32B: 64 GQA layers, 262,144 native context; Qwen2.5-VL-7B: 28 GQA layers) store past context solely in $O(T)$ KV caches, so evicted tokens lose direct attention targets.
Linear-recurrent models keep $O(1)$ state but face fixed-capacity bottlenecks for verbatim identifier recall.
3:1 hybrids—Qwen3.5-9B (24 Gated DeltaNet~\citep{yang2025gateddeltanet} + 8 GQA) and Qwen3.6-35B-A3B (30 GDN + 10 GQA)—pair a continuous $O(1)$ recurrent channel with sparse full-attention layers.
SpillKV runs on both families with frozen weights: bounded GQA pages hold verbatim evidence under compact RoPE (keeping positions inside the native window even beyond 256K), while hybrid GDN layers maintain continuous state across chunks.

\paragraph{Single-Pass Streaming vs.\ State-Carrying Rereading.}
When a query is known up front, chunk-end probing promotes stronger arriving pages over stale context.
When a linking clue arrives only \emph{after} hundreds of candidates have already been evicted, lossless host storage $L_3$ lets Pass~1 retain the late clue and Pass~2 re-stream $L_3$ conditioned on Pass-1 working state.

\section{Method: Zero-Training Read-Time SpillKV}
\label{sec:method}

SpillKV organizes memory into three tiers: (i)~a bounded GPU attention cache holding a system \emph{Sink}, an optional \emph{Pinned Query} (\texttt{PinQ}, hybrids only), an \emph{Elastic L2} pool with allowance $B_{\mathrm{L2}}{=}16{,}384$ tokens ($M_{\max}{=}128$ pages of $P{=}128$ tokens), and an active streaming chunk $L_0$ ($L_{\mathrm{chunk}} \in \{2048, 4096\}$ tokens); (ii)~on hybrid models, the $O(1)$ recurrent GDN matrices (FP32) and short convolution buffers (BF16); and (iii)~the complete plain-text archive $L_3$ on host RAM/disk.
Note that $16\text{K}$ denotes the L2 pool allowance rather than the total live KV length: including Sink, optional \texttt{PinQ}, active chunk, probe, and decode tokens, final live KV lengths reached up to 19,558 tokens on 35B and 19,573 tokens on 9B in our LongBench~v2 runs.
During streaming, attention KV entries in \texttt{Sink}, \texttt{PinQ}, \texttt{L2}, and \texttt{L0} are stored \textbf{unrotated} as $(K_{\mathrm{raw}}, V)$, decoupling KV storage from absolute sequence coordinates; our prototype operates on standard concatenated PyTorch tensors and index gathers.

\begin{algorithm}[t]
\caption{SpillKV Read-Time Streaming \& Pass-2 Rereading}
\label{alg:spillkv}
\begin{algorithmic}[1]
\small
\STATE \textbf{Input:} Archive $L_3$ (tokens $x_{1:T}$), query $Q$, page size $P{=}128$, chunk size $C$, L2 budget $M_{\max}{=}B_{\mathrm{L2}}/P$, flag $\texttt{use\_pinq}$ (\texttt{False} for Pure-TF; optional on Hybrid).
\STATE \textbf{Init:} Reset $\texttt{L2}\leftarrow\emptyset$ and recurrent state $S_{\mathrm{GDN}}\leftarrow 0$ (if hybrid); ingest system prompt into \texttt{Sink}; if $\texttt{use\_pinq}$, ingest $Q$ into \texttt{PinQ} (prefix tokens update $S_{\mathrm{GDN}}$ on hybrids).
\FOR{each chunk $c = 1, \dots, \lceil T/C \rceil$ of $x_{1:T}$}
  \STATE Forward $x_c$ into \texttt{L0} with compact RoPE $[0, K_{\mathrm{len}}{-}1]$, updating $S_{\mathrm{GDN}}$ (if hybrid).
  \STATE Snapshot $S_{\mathrm{GDN}}^{\mathrm{snap}} \leftarrow S_{\mathrm{GDN}}$ (GDN + conv); hide \texttt{PinQ}.
  \STATE Shadow-forward $Q_{\mathrm{probe}}$ over \texttt{[Sink | L2 | L0]}; compute scores $a_t$ via a separate sink-masked softmax (excluding \texttt{Sink} before softmax, keeping causal probe keys) using probe-sum then top-4-head mean over $\mathcal{L}_{\mathrm{up}}$ (Eq.~\ref{eq:tok_score}).
  \STATE Restore $S_{\mathrm{GDN}} \leftarrow S_{\mathrm{GDN}}^{\mathrm{snap}}$; unhide \texttt{PinQ}.
  \STATE Score all L2 and incoming L0 pages via top-$k$ mean (Eq.~\ref{eq:page_score}) from the same probe pass.
  \STATE Keep top $M_{\max}$ pages in chronological page-ID order inside \texttt{L2}; clear \texttt{L0} (evicted text stays lossless in $L_3$).
\ENDFOR
\STATE \textbf{Optional Pass-2 Rereading:} Repeat lines 3--9 over $L_3$ with Pass-1 \texttt{L2} and $S_{\mathrm{GDN}}$ resident (forwarding all chunks, then excluding page IDs already in \texttt{L2} from re-admission).
\STATE \textbf{Decode:} Append $Q$ to \texttt{[Sink | (PinQ) | L2]} and decode with compact RoPE (materializing a pre-rotated cache + FP32 GDN state on hybrids).
\end{algorithmic}
\end{algorithm}

\subsection{Chunk-End Shadow Probing \& Online Rescoring}
\label{sec:online_rescore}

Scoring incoming tokens via chunk-to-query attention ($X \to Q$) suffers from pseudo-sink bias (boilerplate tokens attend to prefix query tokens under separate per-token softmax denominators), while scoring each chunk independently via a query probe ($Q_{\mathrm{probe}} \to L_0$) inflates early chunks normalized over fewer competing keys.
SpillKV addresses both issues via \textbf{chunk-end same-pass online rescoring} (Algorithm~\ref{alg:spillkv}):
After streaming chunk $x_c$ into $L_0$, a short shadow probe $Q_{\mathrm{probe}}$ (\emph{``Question: $\langle Q\rangle$ / Relevant details from the passage above:''}) runs a normal causal backbone forward over \texttt{[Sink | L2 | L0]} (attending to \texttt{Sink}).
In parallel across the upper half of GQA layers $\mathcal{L}_{\mathrm{up}}$ (upper 4 of 8 on 9B, upper 5 of 10 on 35B-A3B, layers 14--27 on 7B, and layers 32--63 on 32B), a separate relevance-scoring softmax explicitly \textbf{masks \texttt{Sink} keys before softmax normalization} while retaining causally visible preceding probe positions in the denominator, then slices weights $A^{(\ell,h)}_{u,t}$ over document positions $t \in \texttt{[L2 | L0]}$.
For each layer $\ell \in \mathcal{L}_{\mathrm{up}}$, we sum attention mass across probe tokens $u \in Q_{\mathrm{probe}}$ \emph{first}, average the top-4 heads per token position, and average across $\mathcal{L}_{\mathrm{up}}$ to obtain per-token relevance simultaneously for cached L2 and incoming $L_0$ tokens:
\begin{equation}
  a_t \;=\; \frac{1}{|\mathcal{L}_{\mathrm{up}}|} \sum_{\ell \in \mathcal{L}_{\mathrm{up}}} \operatorname{MeanTop4}_h \!\left[ \sum_{u \in Q_{\mathrm{probe}}} A^{(\ell,h)}_{u,t} \right].
  \label{eq:tok_score}
\end{equation}
Each 128-token page $p$ is then scored by its top-$k$ token concentration ($k{=}\min(16, |p|)$):
\begin{equation}
  \mathrm{score}(p) \;=\; \frac{1}{k} \sum_{t \in \mathrm{TopK}(p,\, k)} a_t.
  \label{eq:page_score}
\end{equation}
Equation~\eqref{eq:page_score} is an empirical attention-concentration heuristic motivated by Eq.~\eqref{eq:ukeep} rather than a formal estimator of counterfactual recovery loss.
Because existing L2 pages and new $L_0$ pages compete inside the same softmax pass, stronger newly arriving evidence naturally displaces stale pages, and we retain the top $M_{\max}{=}B_{\mathrm{L2}}/128$ pages sorted chronologically by original page ID.

Two safeguards protect the frozen backbone during probing:
(1)~\emph{Shadow GDN Protection (hybrids):} before running $Q_{\mathrm{probe}}$, we snapshot both the FP32 GDN recurrent matrices and the BF16 short convolution buffers and restore them immediately afterward, preventing repeated chunk-end probes from drifting the recurrent stream.
(2)~\emph{Copy-Head Masking:} when \texttt{PinQ} is enabled on hybrids, we hide \texttt{PinQ} during $Q_{\mathrm{probe}}$ so verbatim copy heads cannot attend from $Q_{\mathrm{probe}}$ back to identical tokens in \texttt{PinQ} and starve document pages.

\subsection{Compact RoPE for Zero-YaRN Extrapolation}
\label{sec:compact_rope}

Rotary position adjustment for retained keys was previously introduced in FINCH~\citep{corallo2024finch} (\S5.1).
Caching unrotated keys $K_{\mathrm{raw}}$ in \texttt{[Sink | (PinQ) | L2 | L0]} lets every chunk apply standard 1D RoPE~\citep{su2024roformer} dynamically over contiguous compact positions $\mathrm{pos}_{\mathrm{compact}}{=}[0, 1, \dots, K_{\mathrm{len}}{-}1]$, where live attention span is bounded by
\begin{equation}
  K_{\mathrm{len}} \;\le\; L_{\mathrm{sink}} + L_{\mathrm{pinq}} + B_{\mathrm{L2}} + L_{\mathrm{chunk}} + L_{\mathrm{probe}}.
  \label{eq:klen_bound}
\end{equation}
Relative chronological order among retained pages is preserved while rotary positions never leave the native window even at $T \in \{512\text{K}, 1\text{M}\}$—without YaRN~\citep{peng2024yarn}.
During hybrid decoding, SpillKV materializes a pre-rotated compact-position cache alongside the live FP32 GDN state without re-prefilling $L_3$.

\subsection{Prefix Pinning (\texttt{PinQ} vs.\ \texttt{No-PinQ}) \& Pass-2 Rereading}
\label{sec:pinq_reread}

\paragraph{Architecture-Dependent Prefix Pinning.}
On \textbf{pure Transformers} (0 GDN layers), pinning $Q$ in the prefix offers no recurrent channel to steer; empirically, enabling \texttt{PinQ} on Qwen2.5-VL-7B collapsed 64K 2-hop accuracy from 100.0\% to 6.7\% despite 100\% evidence recall in L2 (Section~\ref{sec:exp_abl}), which we hypothesize stems from duplicate-query copy-head interference during decoding.
We therefore default to prefix-free \texttt{[Sink | L2 | L0]} (\texttt{No-PinQ}) on pure Transformers.
On \textbf{hybrid GDN+GQA models}, prefix \texttt{PinQ} (masked during probing) exposes the query to all 24--30 frozen GDN layers at $t{=}0$, which we hypothesize helps prime recurrent processing alongside exact GQA L2 pages; empirically, \texttt{PinQ} yields higher point accuracy and fewer unparseable outputs on 35B LongBench~v2 (though the direct \texttt{PinQ} vs.\ \texttt{No-PinQ} accuracy difference is not statistically significant, Section~\ref{sec:exp_public}) and slightly lower loose match on 9B AA-LCR-30 (Section~\ref{sec:exp_abl}).

\paragraph{State-Carrying Pass-2 Rereading.}
When a linking clue arrives near the end of an archive after candidate records have already been evicted to $L_3$, Pass~2 re-streams $L_3$ while keeping Pass-1's \texttt{L2} pool and GDN state resident.
In our implementation, Pass~2 forwards each chunk—including pages already cached in \texttt{L2}—through the backbone so recurrent states remain continuous, and excludes already-resident page IDs from L2 re-admission after scoring.
Because the shadow probe jointly attends over the carried Pass-1 clue in \texttt{L2} and each re-read chunk in \texttt{L0}, previously evicted target pages can now be elevated into \texttt{L2}.

\section{Experiments}
\label{sec:experiments}

We evaluate zero-training SpillKV across four strictly frozen backbones on 1$\times$H200 GPUs (141\,GB nominal; BF16 weights/activations, FP32 GDN state on hybrids): hybrids \textbf{Qwen3.5-9B} and \textbf{Qwen3.6-35B-A3B}, and pure Transformers \textbf{Qwen3-VL-32B-Instruct} (vision tower removed) and \textbf{Qwen2.5-VL-7B-Instruct}.
We test (1)~public benchmarks (\textbf{LongBench~v2}, \textbf{AA-LCR-100}), (2)~internal design ablations and zero-YaRN 512K--1M extrapolation, (3)~matched 512K causal rereading, and (4)~verified \texttt{dual\_rescore} scaling and end-to-end LongBench~v2 cost.

\subsection{Public Long-Context Benchmarks: LongBench~v2 \& AA-LCR-100}
\label{sec:exp_public}

\paragraph{LongBench~v2 Setup and Protocol Disclosures.}
We evaluate a 120-question subset of \textbf{LongBench~v2}~\citep{bai2025longbenchv2} drawn from the 503-question benchmark by filtering contexts to $\le$420,000 characters, shuffling per domain with seed \texttt{20261216}, taking up to 20 items per domain, and randomly replenishing from remaining eligible items (yielding 116 unique contexts across 6 domains; 48 easy / 72 hard; 86 short / 34 medium; naturally excluding the `Long' split so every item fits in Full~KV on 1$\times$H200 under a 131K-token context cap, which truncates 5 items on 32B).
All 36 items from an earlier 9B phase-zero pilot belong to this 120-item population (2 of the 5 wins and 1 of the 2 losses on 32B occur on those items); no primary hypothesis was prespecified, and all subset/subgroup analyses below are exploratory and unadjusted for multiplicity.
All SpillKV arms use $B_{\mathrm{L2}}{=}16{,}384$ ($P{=}128$); chunk size is $C{=}4{,}096$ on Qwen3-VL-32B (greedy decoding) and $C{=}2{,}048$ on Qwen3.6-35B-A3B and Qwen3.5-9B (single fixed sampling seed per item under Fair-Decode; Appendix~\ref{app:protocol}).
Within each backbone, final-answer instructions, context truncation, and decoding hyperparameters are shared across arms: all three Qwen3-VL-32B arms (\texttt{SW-16K}, \texttt{No-PinQ}, and \texttt{Full~KV}) share an identical \texttt{Context:\textbackslash n} sink header (\texttt{hdr\_in\_sink=True}), while on hybrid Qwen3.6-35B-A3B, \texttt{PinQ} prepends the query before \texttt{Context:\textbackslash n}.

\begin{table*}[t]
  \centering
  \caption{\textbf{LongBench~v2 ($n{=}120$, 116 unique contexts, Short+Medium) on Hybrid Qwen3.6-35B-A3B ($C{=}2048$) and Pure-Transformer Qwen3-VL-32B-Instruct ($C{=}4096$, \texttt{hdr\_in\_sink=True}), 16K L2 pool, zero training.} Peak memory reports PyTorch max allocated memory (GiB) on 1$\times$H200 (141\,GB nominal). \emph{Unparseable} counts items without an extracted multiple-choice letter (0/120 on 32B vs.\ 26--41/120 on 35B).}
  \label{tab:lbv2}
  \footnotesize
  \setlength{\tabcolsep}{3.8pt}
  \begin{tabular}{lr|cccc|ccc}
    \toprule
    & & \multicolumn{4}{c|}{\textbf{Qwen3.6-35B-A3B (Hybrid, 30+10)}} & \multicolumn{3}{c}{\textbf{Qwen3-VL-32B (Pure-TF, 64 GQA)}} \\
    \cmidrule(lr){3-6} \cmidrule(lr){7-9}
    \textbf{Domain / Subset} & $n$ & \textbf{SW-16K} & \textbf{No-PinQ} & \textbf{PinQ} & \textbf{Full KV} & \textbf{SW-16K} & \textbf{No-PinQ} & \textbf{Full KV} \\
    \midrule
    Long Structured Data & 9 & 11.1 & 33.3 & 44.4 & \textbf{55.6} & \textbf{44.4} & \textbf{44.4} & 33.3 \\
    Long In-Context Learning & 20 & 35.0 & 45.0 & \textbf{60.0} & 40.0 & 35.0 & \textbf{55.0} & 45.0 \\
    Long-Dialogue History & 20 & 30.0 & \textbf{60.0} & 50.0 & \textbf{60.0} & 45.0 & \textbf{50.0} & \textbf{50.0} \\
    Single-Document QA & 32 & 31.2 & 37.5 & \textbf{46.9} & \textbf{46.9} & 43.8 & 43.8 & \textbf{46.9} \\
    Multi-Document QA & 27 & 40.7 & 40.7 & \textbf{51.9} & 40.7 & \textbf{51.9} & \textbf{51.9} & \textbf{51.9} \\
    Code Repo Understanding & 12 & 33.3 & 41.7 & 33.3 & \textbf{50.0} & \textbf{58.3} & \textbf{58.3} & 50.0 \\
    \midrule
    \textbf{Overall ($n{=}120$)} & 120 & 32.5 & 43.3 & \textbf{49.2} & 47.5 & 45.8 & \textbf{50.0} & 47.5 \\
    \quad Easy / Hard & 48 / 72 & 39.6 / 27.8 & 45.8 / \textbf{41.7} & \textbf{62.5} / 40.3 & 58.3 / 40.3 & 45.8 / 45.8 & \textbf{52.1} / \textbf{48.6} & 47.9 / 47.2 \\
    \quad Short / Medium & 86 / 34 & 38.4 / 17.6 & 48.8 / 29.4 & 51.2 / \textbf{44.1} & \textbf{52.3} / 35.3 & 51.2 / 32.4 & \textbf{53.5} / \textbf{41.2} & 52.3 / 35.3 \\
    \midrule
    Mean / Max Alloc.\ (GiB) & -- & 65.7 / 65.8 & 66.3 / 68.0 & 66.3 / 68.0 & 67.3 / 70.3 & 66.4 / 67.2 & \textbf{70.3} / \textbf{80.1} & 74.9 / 96.6 \\
    Mean Latency (s) & -- & 149.0 & 158.2 & \textbf{178.7} & 207.4 & 15.8 & \textbf{20.1} & 28.1 \\
    Unparseable Outputs (/120) & -- & 34 & 41 & 26 & 38 & 0 & 0 & 0 \\
    \bottomrule
  \end{tabular}
\end{table*}

\begin{figure*}[t]
  \centering
  \includegraphics[width=\textwidth]{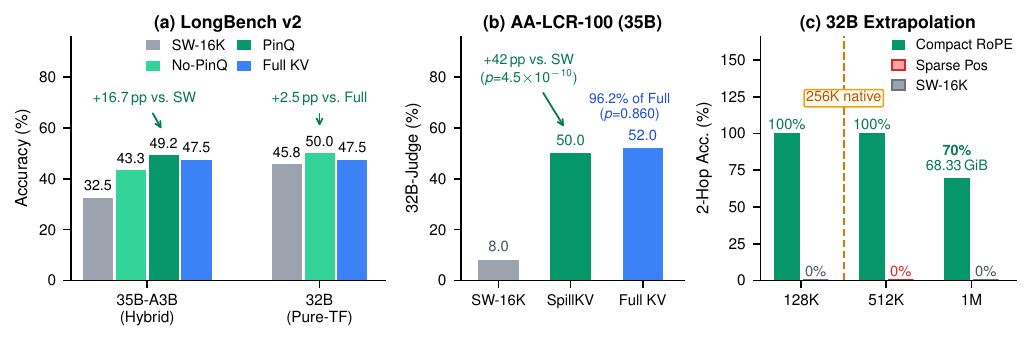}
  \caption{\textbf{Public long-context benchmarks and zero-YaRN extrapolation.} \textbf{(a)}~LongBench~v2 ($n{=}120$): SpillKV (16K L2) beats SW-16K by +16.7\,pp on hybrid 35B ($p{=}3.2{\times}10^{-4}$; \texttt{PinQ} vs.\ \texttt{No-PinQ} $+16/-9$, $p{=}0.2295$) and matches/edges out Full~KV on strictly header-matched pure-Transformer 32B (50.0\% vs.\ 47.5\% Full~KV, $+2.5$\,pp, $p{=}0.453$; 45.8\% SW-16K, $p{=}0.405$). \textbf{(b)}~AA-LCR-100 on 35B-A3B ($n{=}100$, strictly matched no-tool, 16K window/L2, zero truncation, cross-family Qwen3-VL-32B-Instruct judge): SpillKV reaches 50.0\% (\textbf{96.2\%} of Full~KV's 52.0\%, $p{=}0.860$) vs.\ 8.0\% SW-16K ($+42.0$\,pp, $p{=}4.46{\times}10^{-10}$). \textbf{(c)}~Zero-YaRN extrapolation on 256K-native Qwen3-VL-32B ($M{=}256$ 2-hop; $n{=}15$ at 128K/512K compact, $n{=}10$ at 512K sparse and 1M): compact RoPE reaches 100\% at 512K and 70\% at 1M (68.33\,GiB peak), whereas sparse original position IDs and SW-16K score 0\%.}
  \label{fig:public}
\end{figure*}

Table~\ref{tab:lbv2} and Figure~\ref{fig:public}(a) show three main patterns:
\begin{enumerate}
  \item \textbf{Pure-Transformer 32B matches/edges out Full~KV at lower memory and latency:} With matched sink headers (\texttt{hdr\_in\_sink=True}) and greedy decoding, frozen Qwen3-VL-32B (\texttt{No-PinQ}) reaches \textbf{50.0\%} (60/120) vs.\ \textbf{47.5\%} (57/120) \texttt{Full~KV} (\textbf{+2.5\,pp}, exact McNemar $+5/-2$, $p{=}0.453$; vs.\ \texttt{SW-16K} 45.8\%, $+14/-9$, $p{=}0.405$), with 0/120 unparseable across all arms. SpillKV edges out \texttt{Full~KV} on \texttt{Short} (53.5\% vs.\ 52.3\%, $+1/-0$), \texttt{Medium} (41.2\% vs.\ 35.3\%, $+4/-2$, $p{=}0.688$), \texttt{Easy}/\texttt{Hard} (52.1\%/48.6\% vs.\ 47.9\%/47.2\%), uncapped ($n{=}115$: 49.6\% vs.\ 47.8\%, $+3/-1$, $p{=}0.625$), and non-pilot ($n{=}84$: 50.0\% vs.\ 47.6\%, $+3/-1$, $p{=}0.625$), tying on uncapped non-pilot ($n{=}82$: 48.8\%, $+1/-1$). SpillKV also cuts peak allocated memory by \textbf{16.5\,GiB} (80.1 vs.\ 96.6\,GiB; mean 70.3 vs.\ 74.9\,GiB) and mean latency by \textbf{28.6\%} (20.1 vs.\ 28.1\,s; \textbf{41.7\%} on \texttt{medium}, 37.6 vs.\ 64.5\,s).
  \item \textbf{Hybrid 35B-A3B beats SW-16K; \texttt{PinQ} difference is statistically nonsignificant and tied to completion:} On Qwen3.6-35B-A3B, \texttt{No-PinQ} lifts accuracy over \texttt{SW-16K} from 32.5\% to \textbf{43.3\%} (+10.8\,pp, $+20/-7$, $p{=}0.0192$), and \texttt{PinQ} reaches \textbf{49.2\%} (59/120; \textbf{+16.7\,pp} over \texttt{SW-16K}, $+25/-5$, $p{=}0.00032$; no statistically significant difference detected vs.\ 47.5\% Full~KV, $+12/-10$, $p{=}0.8318$). However, the direct \texttt{PinQ} vs.\ \texttt{No-PinQ} difference is $+16/-9$ ($p{=}0.2295$, not statistically significant). Critically, Table~\ref{tab:lbv2} reveals substantial answer-extraction failure under 35B Fair-Decode sampling: missing/unparseable option letters occur on 34 (\texttt{SW-16K}), 41 (\texttt{No-PinQ}), 26 (\texttt{PinQ}), and 38 (\texttt{Full~KV}) of 120 items, and 10 of \texttt{PinQ}'s 16 wins over \texttt{No-PinQ} involve an unparseable \texttt{No-PinQ} output; among the $n{=}70$ items where both arms yield parseable choices, the descriptive conditional comparison is $+6/-3$ ($p{=}0.508$; conditional on post-intervention parseability). Thus, the +5.8\,pp point gain of \texttt{PinQ} over \texttt{No-PinQ} conflates improved answer completion with comprehension. On Qwen3.5-9B, \texttt{PinQ} reaches \textbf{42.5\%} (51/120; 17 unparseable) at 18.7/20.4\,GiB and 169.3\,s mean latency.
  \item \textbf{Domain trade-offs on hybrid 35B:} \texttt{Full~KV} leads \texttt{PinQ} on \textbf{three} domains—Code (50.0\% vs.\ 33.3\%, $-16.7$\,pp), Structured Data (55.6\% vs.\ 44.4\%, $-11.1$\,pp), and Dialogue (60.0\% vs.\ 50.0\%, $-10.0$\,pp)—whereas \texttt{PinQ} leads on ICL (+20.0\,pp) and Multi-Doc QA (+11.1\,pp) and ties Single-Doc QA (46.9\%).
\end{enumerate}

\paragraph{AA-LCR-100 Multi-Document Reasoning (Matched 3-Arm Evaluation).}
On \textbf{AA-LCR-100}~\citep{aa2025lcr} ($n{=}100$, 87.9K--122.1K tokens, mean 106.6K), all three Qwen3.6-35B-A3B arms run under a matched no-tool, 16K-window/L2, Fair-Decode protocol with \textbf{zero answer truncation} (\texttt{no\_truncation=True}; complete answers up to 1,128 chars scored verbatim) by an independent cross-family pure-Transformer judge (\textbf{Qwen3-VL-32B-Instruct}, greedy, thinking off, max 16 tokens, 0.5\% tolerance; Appendix~\ref{app:aalcr}).
In Figure~\ref{fig:public}(b) and Table~\ref{tab:aalcr}, SpillKV (16K L2, \texttt{PinQ}) achieves \textbf{50.0\%} (50/100; loose \textbf{38.75}, recall \textbf{49.60}), retaining \textbf{96.2\%} of \texttt{Full~KV}'s \textbf{52.0\%} (52/100; loose 41.84, recall 51.65; $+15/-17$, $p{=}0.860$) with lower peak memory (66.17 vs.\ 70.22\,GiB) and latency (167.8 vs.\ 178.6\,s), while matched \texttt{SW-16K} collapses to \textbf{8.0\%} (8/100; loose 7.01, recall 16.50; SpillKV \textbf{+42.0\,pp}, $+46/-4$, $p{=}4.46{\times}10^{-10}$, at 66.17 vs.\ 65.70\,GiB).

\subsection{Internal Design Ablations, Counterfactual Checks, and Zero-YaRN Extrapolation}
\label{sec:exp_abl}

To test evidence-grounded two-hop retrieval without format shortcuts, we construct a \textbf{uniform-candidate synthetic $M{=}256$ forward 2-hop benchmark} where all 256 audit records share an identical template (\texttt{XX-YYYY-NNNN} identifiers and figures with three integer digits and one decimal digit), the gold record is chosen uniformly at random, and one bridge sentence links the queried project to its division.
Table~\ref{tab:design_abl} reports counterfactual clue checks, architecture-dependent prefix pinning, mid-scan GDN disruption, and \textbf{internal SpillKV design ablations} isolating compact RoPE, 128-token paging, and shadow GDN state restoration within our engine (we do not claim a head-to-head re-implementation of FINCH's layer-specific schedule~\citep{corallo2024finch}).
Chunk size is $C{=}2{,}048$ on 7B and on 9B AA-LCR-30 ablations (including unprotected GDN), and $C{=}4{,}096$ on 9B synthetic 2-hop and all 32B runs.
For page-level arms, H1/H2 recall accepts a retained page within $\pm 1$ of evidence start; for token-level selection (\texttt{page\_size=1}), recall instead checks whether any retained token falls within the first 32 token positions starting at evidence start.
We note transparently that four ablation JSONs retain aggregate summaries without saved per-item predictions (Appendix~\ref{app:protocol}).

\begin{table*}[t]
  \centering
  \caption{\textbf{Internal SpillKV design ablations, counterfactual checks, and zero-YaRN extrapolation} (16K L2 pool; uniform-candidate synthetic $M{=}256$ 2-hop benchmark; Qwen3-VL-32B native window $= 256\text{K}$, 0 YaRN). $^\dagger$Aggregate summary logs only (no saved item-level predictions). Hybrid 9B uses $C{=}4{,}096$ on 128K 2-hop and $C{=}2{,}048$ on AA-LCR-30. Page-level H1/H2 recall uses $\pm 1$-page tolerance (for \emph{Delete Hop-1}, 6.7\% measures retention near the former clue location); $^\ddagger$token-level (\texttt{page\_size=1}) instead checks whether any retained token falls in the first 32 token positions from evidence start.}
  \label{tab:design_abl}
  \footnotesize
  \setlength{\tabcolsep}{3.6pt}
  \begin{tabular}{llcccc}
    \toprule
    \textbf{Backbone / Scale} & \textbf{Internal Condition} & \textbf{$n$} & \textbf{H1 / H2 Rec.} & \textbf{2-Hop Acc.} & \textbf{AA-LCR-30} \\
    \midrule
    \multirow{5}{*}{Hybrid 9B (4K/2K)$^\dagger$} & \texttt{PinQ} + Shadow GDN Restore & 15 / 30 & 100 / 100 & \textbf{100.0} & 35.28 \\
    & \texttt{No-PinQ} + Shadow GDN Restore & 15 / 30 & 100 / 100 & \textbf{100.0} & \textbf{36.04} \\
    & Unprotected GDN (\texttt{No-PinQ}, no restore) & -- / 30 & -- & -- & 35.13 \\
    & GDN + Conv Wiped Mid-Scan (\texttt{PinQ}) & 15 / 30 & 100 / \textbf{13.3} & \textbf{0.0} & \textbf{14.59} \\
    & CF: Delete / Swap Hop-1 & 15 & 6.7/26.7\,$\mid$\,100/100 & \textbf{0.0} / \textbf{100.0} & -- \\
    \midrule
    \multirow{2}{*}{Pure-TF 7B, 64K (2K)$^\dagger$} & \texttt{No-PinQ} (default Pure-TF) & 15 / 30 & 100 / 100 & \textbf{100.0} & \textbf{20.61} \\
    & With \texttt{PinQ} (prefix-pinning ablation) & 15 / 30 & 100 / 100 & \textbf{6.7} & 20.41 \\
    \midrule
    \multirow{2}{*}{Pure-TF 32B, 128K (4K)$^\dagger$} & 128-Token Pages (default) & 10 / 30 & 100 / 100 & \textbf{100.0} & \textbf{27.02} \\
    & Token-Level (\texttt{page\_size=1}) & 10 / 30 & 100 / 100$^\ddagger$ & 80.0 & 24.66 \\
    \midrule
    \multirow{3}{*}{Pure-TF 32B, 512K--1M} & Compact RoPE, 512K ($2\times$, 4K ch.) & 15 & 100 / 100 & \textbf{100.0} (SW: 0.0) & -- \\
    & Sparse Orig.\ Pos IDs, 512K$^\dagger$ & 10 & 100 / \textbf{30.0} & \textbf{0.0} & -- \\
    & Compact RoPE, 1M ($4\times$, 68.33\,GiB) & 10 & 100 / 100 & \textbf{70.0} (SW: 0.0) & -- \\
    \bottomrule
  \end{tabular}
\end{table*}

Four bounded empirical findings emerge from Table~\ref{tab:design_abl}:
\begin{enumerate}
  \item \textbf{Counterfactual dependence on Hop-1:} Deleting the Hop-1 bridge sentence drops 9B accuracy from 100.0\% to \textbf{0.0\%} (the 6.7\% H1 figure reflects retaining pages near the deleted sentence's former position), while swapping Hop-1 to a different division shifts 15/15 (\textbf{100.0\%}) predictions to the new gold (0.0\% original), verifying dependence on the bridge clue in this single-assignment setup.
  \item \textbf{Recurrent-state sensitivity on hybrids:} Wiping all GDN and convolution states before each chunk collapses 9B 2-hop H2 recall from 100\% to \textbf{13.3\%} (accuracy \textbf{0.0\%}) and drops AA-LCR-30 loose match by \textbf{$-20.69$ points} against its matched \texttt{PinQ} baseline (35.28 $\to$ \textbf{14.59}). Because full-state wiping disrupts all sequential recurrent computation, it shows strong reliance on continuous GDN state during scanning rather than isolating query steering alone. Omitting probe-time GDN restore lowers 9B AA-LCR-30 by \textbf{$-0.91$ points} against its matched \texttt{No-PinQ} baseline (36.04 $\to$ 35.13; \texttt{PinQ} with restore scores 35.28).
  \item \textbf{Prefix-pinning collapse on 7B pure Transformer:} On Qwen2.5-VL-7B (0 GDN, $C{=}2048$), enabling \texttt{PinQ} preserves 100\% H1/H2 recall in L2 yet drops 64K 2-hop accuracy from \textbf{100.0\%} (15/15) to \textbf{6.7\%} (1/15), while AA-LCR-30 is nearly unchanged (20.61 vs.\ 20.41). We hypothesize duplicate-query copy-head interference during decoding; testing direct \texttt{PinQ} ablations on 32B and head-level tracing remain future work.
  \item \textbf{Paging granularity and zero-YaRN compact RoPE on 32B:} On 128K 2-hop ($n{=}10$), 128-token pages score 10/10 (\textbf{100.0\%}) vs.\ 8/10 (80.0\%) for token-level selection (exact paired $p{=}0.50$, statistically inconclusive on 2-hop alone) and improve AA-LCR-30 loose match by \textbf{+2.36} points (27.02 vs.\ 24.66) at comparable total wall time (2-hop: 503.6 vs.\ 492.3\,s; AA-LCR-30: 1,392.2 vs.\ 1,360.8\,s). Beyond the 256K native window without YaRN (Figure~\ref{fig:public}(c)), compact RoPE reaches \textbf{100.0\%} at 512K ($n{=}15$, 68.16--68.33\,GiB allocated) and \textbf{70.0\%} at 1M ($n{=}10$, 100\% $\pm 1$-page H1/H2 recall, 68.18--68.33\,GiB; one of the seven 1M successes has a saved 100-char prediction preview truncated before the final number), whereas sparse original position IDs at 512K ($n{=}10$; no sparse 1M run) collapse to \textbf{0.0\%} (30.0\% H2 recall) and \texttt{SW-16K} scores 0.0\% at 128K/512K/1M. Single-assignment synthetic extrapolation verifies positional stability at $2\times$--$4\times$ native context rather than general 1M multi-document reasoning.
\end{enumerate}

\begin{figure*}[t]
  \centering
  \includegraphics[width=\textwidth]{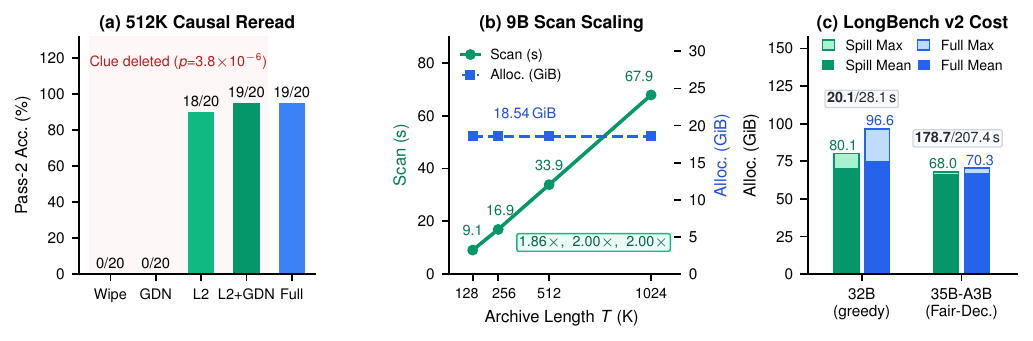}
  \caption{\textbf{Matched 512K causal rereading and verified \texttt{dual\_rescore} systems measurements (1$\times$H200, 141\,GB nominal).} \textbf{(a)}~Five matched intervention arms on identical \texttt{8000+idx} 512K $M{=}256$ examples ($n{=}20$, Qwen3.5-9B): deleting Hop-1 before Pass~2 yields 19/20 (L2+GDN) and 18/20 (L2-only) vs.\ 0/20 (GDN-only or wiped; $p{=}3.81{\times}10^{-6}$ / $7.63{\times}10^{-6}$). \textbf{(b)}~Standalone 9B \texttt{dual\_rescore} (16K L2, 4K chunks, periodic synthetic tokens): scan time scales approx.\ linearly post-warmup ($1.86\times$, $2.00\times$, $2.00\times$) at flat 18.54\,GiB allocated memory. \textbf{(c)}~Real LongBench~v2 ($n{=}120$) mean/max allocated GPU memory and mean scan-plus-decode latency comparing SpillKV (16K L2) vs.\ Full~KV on 32B and 35B.}
  \label{fig:reread_scale}
\end{figure*}

\subsection{512K Causal Rereading and Working-Memory Disentanglement}
\label{sec:exp_reread}

When all $M{=}256$ candidates appear early in a 512K stream and the Hop-1 bridge sentence arrives near the end, single-pass scanning cannot reliably preserve the target record.
In a separate candidate-density sweep on Qwen3.5-9B (seeds $\texttt{5000+100}M\texttt{+idx}$, i.e., \texttt{6600/11400/30600/107400+idx} for $M{\in}\{16,64,256,1024\}$ and \texttt{9000+idx} for the no-Hop-1 control, $n{=}20$ per $M$; Appendix Table~\ref{tab:rev_density}), pre-Hop-1 survival drops from 85.0\% ($M{=}16$) to \textbf{5.0\%} ($M{=}1{,}024$) while Pass-1 accuracy hits \textbf{0.0\%} at $M{\in}\{256, 1024\}$ and state-carrying Pass~2 recovers 85\%--100\% (no-Hop-1 control: 0/10 hits, showing no observed leakage across 10 trials without proving zero leakage).

To test whether carried Pass-1 state \emph{causally} drives Pass-2 recovery, we evaluate five matched arms on identical 512K $M{=}256$ examples (seeds \texttt{8000+idx}, $n{=}20$, 9B, 16K L2; Figure~\ref{fig:reread_scale}(a)).
In \textbf{Arm~A (L2+GDN, Delete Clue)}, physically replacing Hop-1 in $L_3$ with neutral filler after Pass~1 still yields \textbf{19/20 (95.0\%)}, matching \textbf{Arm~C (Full Archive, 19/20)}.
In \textbf{Arm~B (Wipe Both, Delete Clue)}, clearing L2 and GDN drops recovery to \textbf{0/20} ($p{=}3.81{\times}10^{-6}$ vs.\ Arm~A).
Splitting carried state (Pass~1 retains Hop-1's start page in L2 on \textbf{20/20} items) shows \textbf{Arm~A2 (L2 only, GDN zeroed)} recovers \textbf{18/20 (90.0\%)} ($p{=}7.63{\times}10^{-6}$) vs.\ \textbf{0/20} for \textbf{Arm~A1 (GDN only, L2 wiped)}.
Arms~A and~C answer 19/20 correctly (A2: 18/20) while retaining the exact H2 start page in L2 on only \textbf{7/20 (35\%)} items (A2: 9/20; B: 2/20; A1: 1/20).
Thus, within the tested arms, Pass-2 recovery depends causally on carried Pass-1 L2 state rather than GDN state alone, while not being mediated solely by verbatim H2 start-page membership; adjacent pages, contextualized KV representations, and renewed Pass-2 recurrence may also contribute.

\subsection{Verified Systems Scaling and Real-Workload Efficiency}
\label{sec:exp_systems}

Figure~\ref{fig:reread_scale}(b--c) and Appendix Table~\ref{tab:systems} report verified measurements from our \texttt{dual\_rescore}/\texttt{qprobe\_rescore} engine.
On 1$\times$H200 (141\,GB nominal; 16K L2, 4K chunks, periodic synthetic tokens \texttt{100+(k mod 5000)}, single warm run/length), 9B scans 128K/256K/512K/1M tokens in \textbf{9.11/16.93/33.88/67.86\,s} (doubling ratios $1.86\times$, $2.00\times$, $2.00\times$: approx.\ linear post-warmup) at flat \textbf{18.54\,GiB} PyTorch peak allocated memory (excluding allocator reservation and non-PyTorch CUDA overhead).
On LongBench~v2 ($n{=}120$, $\le$131K; Table~\ref{tab:lbv2}, Figure~\ref{fig:reread_scale}(c); scan-plus-decode wall time excluding tokenization), SpillKV reduces both latency and memory vs.\ Full~KV:
on 32B (4K chunks, greedy), \texttt{No-PinQ} cuts mean latency by 28.6\% from 28.1 to \textbf{20.1\,s} (64.5 $\to$ \textbf{37.6\,s} mean on \texttt{medium}) and allocated memory from 74.9/96.6 to \textbf{70.3/80.1\,GiB} (68.16--68.33\,GiB at 512K--1M on 2-hop);
on 35B-A3B (2K chunks, Fair-Decode), \texttt{PinQ} cuts mean latency from 207.4 to \textbf{178.7\,s} (\texttt{No-PinQ}: 158.2\,s) and allocated memory from 67.3/70.3 to \textbf{66.3/68.0\,GiB}.

\section{Related Work}
\label{sec:related}

\paragraph{KV Eviction, Chunk Compression, and Offloading.}
StreamingLLM~\citep{xiao2024streamingllm}, H2O~\citep{zhang2023h2o}, SnapKV~\citep{li2024snapkv}, PyramidKV~\citep{cai2024pyramidkv}, QUEST~\citep{tang2024quest}, and ChunkKV~\citep{liu2025chunkkv} prune or compress KV caches on GPU, while ShadowKV~\citep{sun2024shadowkv} and InfiniGen~\citep{lee2024infinigen} offload KV tensors to host RAM.
Most closely related, \textbf{FINCH}~\citep{corallo2024finch} introduced prompt-guided chunked KV compression on pure Transformers with joint retained/incoming scoring and rotary position adjustment (\S5.1).
SpillKV keeps the plain-text archive (not host KV tensors) as lossless $L_3$ for state-carrying Pass-2 rereading, uses a shared 128-token upper-GQA paged pool, adds hybrid shadow GDN/conv protection, and characterizes \texttt{PinQ} vs.\ \texttt{No-PinQ} across architectures.

\paragraph{Hybrid Architectures and External Archive Systems.}
Jamba~\citep{lieber2024jamba} and Gated DeltaNet hybrids~\citep{yang2025gateddeltanet,qwen2026qwen35_9b,qwen2026qwen36_35b} pair fixed-size recurrence with sparse attention, whereas RAG~\citep{lewis2020rag} and MemGPT~\citep{packer2023memgpt} retrieve from external stores; SpillKV provides a complementary zero-training read-time engine without external indices or learned retrievers.

\section{Limitations, Scope Boundary, and Conclusion}
\label{sec:conclusion}

\paragraph{Scope Boundary and Limitations.}
We study strictly \textbf{zero-training, read-time} recoverable forgetting over a lossless plain-text host archive; query-agnostic write-time selection is orthogonal future work.
Key limitations bound our conclusions:
(1)~\emph{Benchmark coverage and variance:} LongBench~v2 tests a 120-item Short+Medium subset (overlapping 36 pilot items) where 35B uses one Fair-Decode sampling seed with high unparseable rates (\texttt{PinQ} vs.\ \texttt{No-PinQ} $p{=}0.2295$), and matched AA-LCR-100 evaluation is run on 35B-A3B under one Fair-Decode seed.
(2)~\emph{Systems \& logs:} SpillKV pays $O(T)$ scan time per query (67.9\,s/1M synthetic on 9B; matched real-corpus 1M Full~KV timings remain future work), Pass~2 is triggered programmatically, and four internal ablation files retain summary metrics without per-item predictions.
(3)~\emph{Mechanistic \& synthetic scope:} Full GDN+conv wiping disrupts sequential computation beyond query steering, 32B \texttt{PinQ} ablations and head tracing remain open, Eq.~\eqref{eq:ukeep} is conceptual motivation, and single-assignment 2-hop streams establish zero-YaRN positional stability and causal state transfer rather than general 1M reasoning.

\paragraph{Conclusion.}
With lossless host storage, GPU KV eviction becomes a recoverable read-time allocation problem.
SpillKV lets frozen pure Transformers and hybrid GDN+GQA models stream 128K--1M archives under bounded working memory with zero training: matching/edging out Full~KV on header-matched 32B LongBench~v2 (\textbf{50.0\%} vs.\ 47.5\%, $+5/-2$, $p{=}0.453$; $-16.5$\,GiB peak, $-28.6\%$ latency), gaining +16.7\,pp over SW-16K on 35B LongBench~v2 (\textbf{49.2\%}) and \textbf{+42.0\,pp} on matched AA-LCR-100 (\textbf{50.0\%} vs.\ 8.0\%, $p{=}4.46{\times}10^{-10}$; 96.2\% of Full~KV), extrapolating 256K-native 32B without YaRN to 512K (100\%) and 1M (70\%, 68.33\,GiB), and recovering \textbf{19/20} (\textbf{18/20} L2-only vs.\ 0/20 wiped) after clue deletion.

\clearpage
\section*{Impact Statement}
This paper presents a zero-training, bounded-memory read-time streaming algorithm for long-context language models.
By bounding allocated GPU KV memory during long-document reading without modifying model weights, SpillKV can broaden access to long-context inference on memory-constrained accelerators without introducing novel generative misuse risks beyond existing open-weight models.
At the same time, treating GPU eviction as recoverable relies on retaining a complete, lossless plain-text archive $L_3$ on host storage, which introduces concrete privacy, data-governance, and deletion-compliance considerations: sensitive user documents or personal data persisted in $L_3$ must be encrypted, access-controlled, and reliably purged upon user deletion requests (including any cached GPU KV pages derived from redacted text) rather than left indefinitely in archival storage.

\section*{AI Disclosure Statement}
Generative AI assistants were used substantively under author direction and oversight during software engineering (benchmark harness scripts, figure-generation scripts, and LaTeX formatting), editorial revision of prose, and automated numerical/provenance auditing against saved JSON artifacts.
In addition, an independent cross-family automated offline LLM judge (\textbf{Qwen3-VL-32B-Instruct}, greedy decoding, thinking disabled, 0.5\% numerical rounding tolerance, max 16 tokens, zero answer truncation; full protocol in Appendix~\ref{app:aalcr}) was used substantively to score complete free-form Qwen3.6-35B-A3B answers on AA-LCR-100 alongside deterministic string-overlap metrics.
The authors directed the research design, experimental scope, and scientific claims, and reviewed all reported results, disclosures, and limitations; as noted in Section~\ref{sec:exp_abl} and Appendix~\ref{app:protocol}, four internal ablation logs retain aggregate summaries without saved per-item predictions.

\bibliography{refs}
\bibliographystyle{icml2027}

\newpage
\appendix
\onecolumn

\section{AA-LCR-100 Strictly Matched 35B Results and Cross-Family Judge Protocol}
\label{app:aalcr}

Table~\ref{tab:aalcr} reports both independent cross-family \textbf{Qwen3-VL-32B-Instruct} LLM-judge accuracy and deterministic string-overlap metrics (loose match and token recall), together with peak allocated GPU memory and mean end-to-end latency, on AA-LCR-100 ($n{=}100$, context lengths 87.9K--122.1K, mean 106.6K tokens)~\citep{aa2025lcr}.

\paragraph{Strictly Matched 3-Arm Protocol and Independent Cross-Family LLM Judge.}
All three Qwen3.6-35B-A3B arms (\texttt{SW-16K}, \texttt{SpillKV 16K L2}, and \texttt{Full~KV}) were executed under an identical no-tool, Fair-Decode configuration ($C{=}2{,}048$, $\mathrm{max\_ctx}{=}131{,}072$, $\mathrm{temp}{=}0.6$, $\mathrm{top\_p}{=}0.95$, repetition penalty $1.05$, max 2,048 tokens with 256-token answer reserve, and \textbf{zero answer truncation}: \texttt{no\_truncation=True}), each merged from two complete 50-item shards (\texttt{*\_s0.json}, \texttt{*\_s1.json}) over the same 100 paired items and gold references.
Complete untruncated candidate answers (up to 1,024 / 1,115 / 1,128 characters across SpillKV / Full~KV / SW-16K) were saved verbatim and scored offline by an independent cross-family pure-Transformer judge—frozen \textbf{Qwen3-VL-32B-Instruct} (BF16, \texttt{eval} mode)—using a strict binary factual-equivalence rubric (\texttt{CORRECT} vs.\ \texttt{INCORRECT}): candidates are marked \texttt{CORRECT} if they convey the exact factual answer (allowing minor formatting variation, numerical rounding within \textbf{0.5\%}, or additional correct explanation) and \texttt{INCORRECT} for wrong numbers/entities, missing required elements in multi-item answers, contradictions, or abstentions.
Judge generation used greedy decoding (\texttt{do\_sample=False}), thinking disabled (\texttt{enable\_thinking=False}), and \texttt{max\_new\_tokens=16}.
Verdicts were parsed deterministically by uppercase substring matching (checking \texttt{INCORRECT} before \texttt{CORRECT}, defaulting to 0 otherwise); empty or whitespace-only predictions returned 0 (\texttt{EMPTY}) without model invocation.
Complete predictions, gold references, and judge verdicts are preserved verbatim in \texttt{aalcr100\_35b\_matched\_judge\_32b.json} and the merged per-arm JSON files, with exact agreement on all 100 items across every arm.

\begin{table}[ht]
  \centering
  \caption{\textbf{AA-LCR-100 ($n{=}100$, Qwen3.6-35B-A3B) strictly matched 3-arm results (no tools, 16K window/L2, zero truncation, cross-family Qwen3-VL-32B-Instruct judge).} Exact two-sided paired McNemar tests: SpillKV vs.\ Full~KV $+15/-17$ ($p{=}0.860$; SpillKV retains \textbf{96.2\%} of Full~KV accuracy); SpillKV vs.\ SW-16K $+46/-4$ (\textbf{+42.0\,pp}, $p{=}4.46{\times}10^{-10}$). Complete untruncated predictions (max 1,024--1,128 chars) are saved and scored identically across all metrics.}
  \label{tab:aalcr}
  \footnotesize
  \setlength{\tabcolsep}{5.0pt}
  \begin{tabular}{lccccc}
    \toprule
    \textbf{Method (Qwen3.6-35B-A3B, No Tools)} & \textbf{32B-Judge (\%)} & \textbf{Mean Loose} & \textbf{Mean Recall} & \textbf{Peak Alloc.\ (GiB)} & \textbf{Mean Lat.\ (s)} \\
    \midrule
    SW-16K (16K window) & 8.0 & 7.01 & 16.50 & 65.70 & 147.5 \\
    \textbf{SpillKV (16K L2, \texttt{PinQ})} & \textbf{50.0} & 38.75 & 49.60 & \textbf{66.17} & \textbf{167.8} \\
    Full KV (131K cap) & 52.0 & 41.84 & 51.65 & 70.22 & 178.6 \\
    \bottomrule
  \end{tabular}
\end{table}

\section{Verified \texttt{dual\_rescore} Systems Scaling and LongBench~v2 Real Cost}
\label{app:systems}

Table~\ref{tab:systems} collects only verified measurements from our actual \texttt{dual\_rescore} / \texttt{qprobe\_rescore} engine on single NVIDIA H200 GPUs (141\,GB nominal capacity; memory reported as PyTorch \texttt{max\_memory\_allocated} in GiB).
Top: standalone Qwen3.5-9B scan time and allocated memory over periodic synthetic tokens (\texttt{100 + (k mod 5000)}, 4K chunks, 16K L2, warm GPU, single measurement per length), showing approximately linear scan time after warmup ($1.86\times$, $2.00\times$, $2.00\times$ per doubling) and flat 18.54\,GiB allocated memory.
Bottom: end-to-end LongBench~v2 ($n{=}120$; \texttt{Medium} split $n{=}34$) mean scan-plus-decode wall-clock time (timers start after document tokenization, excluding preprocessing) and peak allocated memory across all evaluated arms. Note that \emph{Medium Mean} denotes the arithmetic mean across the 34 Medium-split items (not median latency; e.g., overall 32B Full~KV median latency is 16.0\,s).

\begin{table}[ht]
  \centering
  \caption{\textbf{Verified \texttt{dual\_rescore} / \texttt{qprobe\_rescore} systems measurements on 1$\times$H200 (141\,GB nominal).} Top: standalone Qwen3.5-9B 128K--1M synthetic scan scaling (16K L2, 4K chunks, warm GPU). Bottom: real LongBench~v2 ($n{=}120$) mean scan-plus-decode wall-clock latency (excluding document tokenization) and PyTorch allocated memory; \emph{Medium Mean} is the mean on the Medium split ($n{=}34$), not median latency.}
  \label{tab:systems}
  \footnotesize
  \setlength{\tabcolsep}{4.6pt}
  \begin{tabular}{lcccc}
    \toprule
    \multicolumn{5}{l}{\textbf{A. Standalone Qwen3.5-9B \texttt{dual\_rescore} (16K L2, 4K chunks, periodic synthetic tokens)}} \\
    \midrule
    \textbf{Metric} & \textbf{128K} & \textbf{256K} & \textbf{512K} & \textbf{1M} \\
    \midrule
    Scan Time (s) & 9.11 & 16.93 ($1.86\times$) & 33.88 ($2.00\times$) & 67.86 ($2.00\times$) \\
    Peak Allocated Memory (GiB) & 18.54 & 18.54 & 18.54 & 18.54 \\
    \midrule
    \multicolumn{5}{l}{\textbf{B. Real LongBench~v2 Scan-Plus-Decode Cost ($n{=}120$, Short $n{=}86$ + Medium $n{=}34$, $\le$131K cap)}} \\
    \midrule
    \textbf{Backbone / Arm} & \textbf{Mean (s)} & \textbf{Medium Mean (s)} & \textbf{Mean Alloc.\ (GiB)} & \textbf{Max Alloc.\ (GiB)} \\
    \midrule
    Qwen3-VL-32B SW-16K (4K, greedy) & 15.8 & 29.9 & 66.4 & 67.2 \\
    Qwen3-VL-32B \textbf{SpillKV No-PinQ} (4K, greedy) & \textbf{20.1} & \textbf{37.6} & \textbf{70.3} & \textbf{80.1} \\
    Qwen3-VL-32B Full KV (greedy) & 28.1 & 64.5 & 74.9 & 96.6 \\
    \midrule
    Qwen3.6-35B-A3B SW-16K (2K, Fair-Dec.) & 149.0 & 156.0 & 65.7 & 65.8 \\
    Qwen3.6-35B-A3B SpillKV No-PinQ (2K) & 158.2 & 154.0 & 66.3 & 68.0 \\
    Qwen3.6-35B-A3B \textbf{SpillKV PinQ} (2K) & \textbf{178.7} & \textbf{173.8} & \textbf{66.3} & \textbf{68.0} \\
    Qwen3.6-35B-A3B Full KV (Fair-Dec.) & 207.4 & 198.2 & 67.3 & 70.3 \\
    \midrule
    Qwen3.5-9B SpillKV PinQ (2K, Fair-Dec.) & 169.3 & 181.7 & 18.7 & 20.4 \\
    \bottomrule
  \end{tabular}
\end{table}

\section{Reverse-Order Density Sweep and Experimental Protocol Details}
\label{app:protocol}

\paragraph{512K Reverse-Order Candidate-Density Sweep (Separate Seed Families).}
Table~\ref{tab:rev_density} reports the separate \texttt{mech\_reverse\_density\_v2} sweep on Qwen3.5-9B ($n{=}20$ per density $M \in \{16, 64, 256, 1024\}$), generated with density-dependent seeds $\texttt{seed = 5000 + 100*M + idx}$ (\texttt{6600+idx} for $M{=}16$, \texttt{11400+idx} for $M{=}64$, \texttt{30600+idx} for $M{=}256$, and \texttt{107400+idx} for $M{=}1024$), plus a no-Hop-1 control ($M{=}256$, $n{=}10$) using \texttt{9000+idx}—all distinct from the matched \texttt{8000+idx} causal deletion suite in Section~\ref{sec:exp_reread}.
As candidate density $M$ increases, pre-Hop-1 survival of the target H2 record decreases monotonically to \textbf{5.0\%} at $M{=}1{,}024$ while Pass-1 accuracy reaches \textbf{0.0\%} at $M{\in}\{256, 1024\}$; carrying Pass-1 working state into Pass~2 recovers 85.0\%--100.0\%.
The no-Hop-1 control ($M{=}256$, $n{=}10$) yields 0/10 hits on both passes (no observed leakage in 10 trials).

\begin{table}[ht]
  \centering
  \caption{\textbf{512K reverse-order candidate-density sweep (Qwen3.5-9B, 16K L2, generator formula $\texttt{seed = 5000 + 100*M + idx}$, No-H1 control \texttt{9000+idx}; distinct from the \texttt{8000+idx} causal suite in Figure~\ref{fig:reread_scale}(a)).} Pre-Hop-1 H2 survival drops to 5.0\% while Pass-1 accuracy reaches 0.0\%; state-carrying Pass~2 recovers 85\%--100\%.}
  \label{tab:rev_density}
  \footnotesize
  \setlength{\tabcolsep}{4.6pt}
  \begin{tabular}{lccccc}
    \toprule
    \textbf{Candidate Density $M$ (Seed Family)} & \textbf{Pre-H1 Surv.} & \textbf{Pass-1 Acc.} & \textbf{Pass-1 H1/H2} & \textbf{Pass-2 Acc.} & \textbf{Pass-2 H1/H2} \\
    \midrule
    $M{=}16$ ($n{=}20$, \texttt{6600+idx}) & 85.0\% & 50.0\% & 100 / 60\% & \textbf{100.0\%} & 100 / 80\% \\
    $M{=}64$ ($n{=}20$, \texttt{11400+idx}) & 35.0\% & 15.0\% & 95 / 25\% & \textbf{90.0\%} & 95 / 60\% \\
    $M{=}256$ ($n{=}20$, \texttt{30600+idx}) & 25.0\% & 0.0\% & 100 / 10\% & \textbf{85.0\%} & 100 / 55\% \\
    $M{=}1024$ ($n{=}20$, \texttt{107400+idx}) & 5.0\% & 0.0\% & 100 / 5\% & \textbf{100.0\%} & 100 / 50\% \\
    \midrule
    No-H1 Ctrl ($M{=}256$, $n{=}10$, \texttt{9000+idx}) & -- & 0.0\% & -- & 0.0\% & -- \\
    \bottomrule
  \end{tabular}
\end{table}

\paragraph{Hyperparameters, Decoding, Statistical Tests, and Provenance.}
All experiments run on NVIDIA H200 GPUs (141\,GB nominal) with strictly frozen open weights in BF16 (plus FP32 GDN recurrent state matrices on hybrids).
\begin{itemize}
  \item \textbf{LongBench~v2 ($n{=}120$):} Subset constructed via 420,000-character context filtering, seed \texttt{20261216}, up to 20 shuffled items per domain, and random replenishment (overlapping all 36 items of an earlier 9B phase-zero pilot). Qwen3.6-35B-A3B and Qwen3.5-9B use Fair-Decode sampling ($\mathrm{temp}{=}0.6$, $\mathrm{top\_p}{=}0.95$, repetition penalty $1.05$, max 2,048 tokens with 256-token answer reserve, single seed $1042{+}\text{idx}$ per item, $C{=}2{,}048$, $P{=}128$, $B_{\mathrm{L2}}{=}16{,}384$). Qwen3-VL-32B-Instruct uses greedy decoding ($\mathrm{temp}{=}0.0$, max 64 tokens, $C{=}4{,}096$, $P{=}128$, $B_{\mathrm{L2}}{=}16{,}384$) with its vision tower dropped so Full~KV fits up to 131K on 1$\times$H200. Final live KV tokens reached up to 19,558 (35B) and 19,573 (9B). All paired hypothesis tests are exact two-sided conditional binomial McNemar tests over item-level discordant pairs.
  \item \textbf{Uniform-Candidate Synthetic 2-Hop, Extrapolation, and Causal Rereading:} All runs use greedy decoding, $P{=}128$ (except $P{=}1$ in the token-selection ablation), $B_{\mathrm{L2}}{=}16{,}384$, sink-masked probe attention summed across probe tokens first, averaged over the top-4 heads per layer, and averaged across upper-half GQA layers (Eq.~\ref{eq:tok_score}), with top-16 token concentration per page (Eq.~\ref{eq:page_score}). Chunk size is $C{=}2{,}048$ on Qwen2.5-VL-7B and on 9B AA-LCR-30 ablations, and $C{=}4{,}096$ on 9B synthetic 2-hop/rereading and all Qwen3-VL-32B runs.
  \item \textbf{Log provenance:} Saved JSON artifacts fall into three tiers: (i)~item-level metric records retaining 100\% complete untruncated final answers (\texttt{no\_truncation=True}) for all three header-matched 32B LongBench~v2 arms (\texttt{lbv2\_qwen3\_32b\_hdr\_merged.json}), all three matched 35B AA-LCR-100 arms and cross-family judge verdicts (\texttt{aalcr100\_35b\_matched\_judge\_32b.json} and merged \texttt{35b\_*\_all.json}, max 1,024--1,128 chars), and the 512K 5-arm causal interventions (\texttt{full\_ans}); (ii)~item-level metric records retaining potentially truncated predictions for hybrid LongBench~v2 (stored at 300/350 chars; reported accuracies use pre-truncation \texttt{pick}/\texttt{score} fields) and 512K/1M 32B extrapolation (100-char previews, including 1M index~6 gold \texttt{510.6} whose preview ends before the final number), plus item-level metrics without answer previews for the reverse-density sweep; and (iii)~four internal ablation files (\texttt{finch\_clean\_2hop\_9b.json}, \texttt{pure\_transformer\_finch\_7b.json}, \texttt{finch\_3ablation.json}, and \texttt{qwen3\_32b\_2hop\_128k.json}) retaining aggregate summary statistics without saved per-item outputs.
\end{itemize}

\end{document}